# Use, but Verify: The Promise and Limits of AI in Psychological Research

Fernando Marmolejo-Ramos [↺], Sergio Rojas-Galeano [^], Julian Tejada [□]

[↺] College of Human Sciences and Culture, Flinders University, Adelaide, Australia

[^] Universidad Distrital Francisco José de Caldas, Bogotá, Colombia

[□] Universidade Federal de Sergipe, São Cristóvão, Brazil.

Correspondence: fernando.marmolejoramos@flinders.edu.au

# Abstract

Large language models (LLMs) are entering every stage of psychological research, but the evidence for what they do reliably is uneven. This narrative review examines four uses: sharpening construct definitions and supporting evidence synthesis; assisting data modelling, including work with sensitive data; reviewing one's own work and that of peers; and conducting research with varying degrees of autonomy. Independent evaluations show that LLM-based literature search agents extract data at close to human accuracy (81.4% against 86.7% in one psychological review) but retrieve with low sensitivity (25.5% to 69.2% against 92.3% to 98.0% for conventional searching). Embedding-based methods that detect construct overlap and predict item correlations from text are the best-validated contribution to scale development. Conversational "vibe modelling" supports exploratory, Socratic model-building but carries a risk of unreported analytic flexibility. For sensitive data, asking an LLM to write simulation code from metadata is more defensible than asking it to emit synthetic rows or uploading data to cloud synthesisers. LLM review comments overlap with human reviewers' about as often as two humans overlap, yet most publishers and funders still prohibit uploading confidential manuscripts. Autonomous "AI Scientist" systems have produced one manuscript that cleared peer review at a conference workshop, but they often fail under independent evaluation and score near the floor in a recent multi-system benchmark. The evidence supports a human-directed model in which the researcher sets the structure, the AI drafts checkable components and the researcher verifies them. This model fits Monte Carlo simulation studies particularly well because the truth is known. A ten-point checklist is provided.

# 1. Introduction

Language is central to psychological measurement, experimentation and reporting, which is why LLMs have been described as having the potential to transform the field while not yet being ready for its most consequential applications (Demszky et al., 2023). The appeal is productivity. The risk, as Messeri and Crockett (2024) argue, is that tools promising to overcome human limitations leave researchers believing they understand more than they do, and narrow the range of questions and methods a field pursues.

This review asks a practical question: for which research tasks does current evidence show that AI assistance is reliable enough to use, and under what checks? It covers four areas that follow the research workflow. Section 2 addresses the generation and sharpening of psychological constructs, including LLM-based agents for systematic reviews and scale development. Section 3 addresses data modelling, including conversational model-building and two routes to a synthetic sandbox for sensitive data. Section 4 addresses AI as a reviewer of one's own work and that of peers. Section 5 considers future directions, contrasting fully autonomous “AI Scientist” systems with a human-directed alternative, and applies that alternative to simulation studies that compare statistical tests.

The review is narrative, not systematic. Sources were located through database and web searches to November 2026, with priority given to independent, peer-reviewed evaluations and to primary policy documents. Preprints, vendor claims and publisher surveys are identified as such wherever they are used.

A central argument of this paper is that the usefulness and reliability of AI assistance in psychological research depend, in part, on the extent to which its outputs can be independently verified. We distinguish between two broad forms of assistance:

- *Verifiable AI assistance*: involves tasks whose outputs can be checked against independent sources of evidence, such as original documents, empirical data, executable code, known parameters or established reporting standards. Examples include extracting information from source documents, checking statistical calculations, testing simulation code against known data-generating mechanisms and auditing manuscript compliance with reporting guidelines.
- *Judgement-dependent AI assistance*: this case, by contrast, involves tasks that require substantive assessments of conceptual adequacy, theoretical importance, novelty, scientific significance or evidential sufficiency. Such judgements may draw on external evidence, but they cannot generally be validated through simple comparison with an independent reference. Examples include determining whether a construct is theoretically meaningful, whether a research question is important, whether a study makes an original contribution or whether its conclusions are scientifically warranted.

Although this distinction is not absolute and many research tasks involve both forms of assistance, it provides a useful basis for evaluating where AI can contribute reliably, where human oversight is indispensable and how responsibilities should be allocated between researchers and AI systems.

## 2. AI for Generating and Sharpening Psychological Constructs and Measurements

### *2.1 Why construct precision is the bottleneck*

The case for AI-assisted construct work rests on an established critique of measurement. Flake and Fried (2020) argue that undisclosed and unjustified measurement decisions threaten validity as much as questionable statistical practices do, and their first question for researchers is what the construct is and how it is defined. Scale-development guidance agrees: Boateng et al. (2018) begin with domain identification and item generation, Clark and Watson (1995, 2019) place a precise, theory-grounded definition before item writing, and the *Standards for Educational and Psychological Testing* require the construct and its intended interpretations to be specified (American Educational Research Association et al., 2014). Loose definitions produce jingle fallacies, in which different constructs share a name, and jangle fallacies, in which the same construct is assigned multiple names with similar or overlapping meanings. Precise definitions therefore matter most at the point where items are written and scales are assembled.

AI assistants can support construct precision through several complementary tasks: generating potential measurement items that translate abstract definitions into observable indicators; identifying underlying dimensions to clarify the construct's conceptual structure; comparing definitions across academic sources to establish theoretical consistency and delineate conceptual boundaries; detecting terminological overlap to distinguish related but potentially different constructs; and organising items into conceptually coherent categories to ensure alignment between measurement items and their intended dimensions. Collectively, these capabilities can help reduce ambiguity, conceptual overlap and construct underrepresentation during scale development.

### ***2.2 LLM tools for systematic reviews and meta-analyses***

A rigorous synthesis requires comprehensive, reproducible searching and reliable coding (Cooper et al., 2009). Although LLM-based tools are increasingly being explored to commit to that standard, their performance remains uneven. Evidence from independent evaluations of Elicit (*https://elicit.com*), one of the most extensively studied tools in this context, illustrates this disparity. While its data-extraction capabilities appear comparatively promising, its ability to retrieve relevant literature is substantially more limited (Table 1). Lau and Golder (2025) compared Elicit with the searches of four completed evidence syntheses and found sensitivity between 25.5% and 69.2% (mean 39.5%) with precision between 35.6% and 46.2%, whereas the original searches achieved sensitivity of 92.3% to 98.0%. Bernard et al. (2025) replicated an umbrella review and Elicit retrieved 3 of the 17 included reviews (17.6%), although it also found three eligible studies that the human reviewers had missed.

Extraction performs better. In a systematic review of psychological factors in dermatological conditions, Hilkenmeier et al. (2025) assessed 602 data points from 43 studies against a consensus standard and found Elicit accurate for 81.4% and the human extractor for 86.7%; they propose Elicit as a semi-automated second reviewer. Bianchi et al. (2025) compared extractions from 20 randomised controlled trials and rated Elicit's output as more detailed than the human's in 29.3% of cases, equal in 20.7%, partially equal in 45.7% and deviating in 4.3%, with nuanced variables such as intervention effects almost always only partially equal.

**Table 1**

*Independent and Vendor Evaluations of Elicit for Evidence Synthesis*

| Source | Design | Main result | Evidence type |
| --- | --- | --- | --- |
| Lau & Golder (2025) | Search compared with four completed evidence syntheses | Sensitivity 25.5–69.2% (mean 39.5%); precision 35.6–46.2%. Conventional searches: sensitivity 92.3–98.0% | Peer-reviewed, independent |
| Bernard et al. (2025) | Replication of an umbrella review | 3 of 17 included reviews found (17.6%); 3 eligible studies found that humans missed | Peer-reviewed, independent |
| Hilkenmeier et al. (2025) | Second extractor in a psychological systematic review; 43 studies, 602 data points | Accuracy 81.4% (Elicit) against 86.7% (human) | Peer-reviewed, independent |

| Source | Design | Main result | Evidence type |
| --- | --- | --- | --- |
| Bianchi et al. (2025) | Extraction from 20 randomised controlled trials | More 29.3%, equal 20.7%, partially equal 45.7%, deviating 4.3% | Peer-reviewed, independent |
| Elicit (vendor documentation) | Internal and partner evaluations | 94–99.5% screening recall; 94–99% extraction accuracy | Vendor claim |

*Note.* Sensitivity is the proportion of a completed review's included studies that the tool retrieved. Vendor figures describe screening of a pre-defined candidate set, which is a different task from searching.

The gap between vendor recall and independent sensitivity is partly definitional, because vendors usually report performance on a fixed candidate set while independent studies measure search recall against a finished review. The practical conclusion holds either way: an LLM tool cannot replace database searching, but it can serve as a supplementary search, a second screener and an adjudicated second extractor. Open-source active-learning screeners that run locally, such as ASReview (van de Schoot et al., 2021), offer a transparent alternative for the screening step. General-purpose AI chatbots should be used with caution when assembling a literature review; e.g., in 2023 researchers found that 55% of references generated by GPT-3.5 and 18% of those generated by GPT-4 were fabricated (Walters & Wilder, 2023).

Guidance has converged on human responsibility. The joint position statement of Cochrane, the Campbell Collaboration, JBI and the Collaboration for Environmental Evidence states that evidence synthesists remain ultimately responsible for their work, that AI use requires human oversight and must not compromise rigour, and that its use must be reported transparently (Flemyng et al., 2025).

### *2.3 Source-grounded AI for construct refinement*

A promising approach to construct development is to use source-grounded AI tools, such as NotebookLM (https://notebook.google.com/), to analyse a curated corpus of relevant theoretical papers and books. This can be organised into three stages: First, identifying explicit and implicit definitions of the construct, with page-level citations; second, comparing their defining features, boundary conditions, theoretical assumptions and relationships with neighbouring constructs; and third, generating candidate redefinitions informed by this comparative analysis. By grounding their responses in researcher-supplied documents and providing traceable references, such tools can facilitate the systematic examination of existing conceptualisations and the development of more precise, theoretically informed definitions. However, extracted information and generated definitions must be checked against the original sources and critically evaluated by researchers, who retain responsibility for establishing the construct's final conceptual boundaries.

Evidence on faithfulness is positive but thin. Hagar et al. (2025), in a preprint, tested three tools on a 300-document corpus and found at least one hallucination in 13% of NotebookLM responses (2 of 15), against 40% for ChatGPT (6 of 15) and for Gemini (4 of 10). The most common failure was overconfident or unattributed interpretation, which is the specific risk when a researcher asks for a redefinition. Four limits follow for construct development: (i) Grounding guarantees provenance, not correctness, so a confused definition in the corpus is reproduced faithfully. (ii) The choice of corpus shapes the definition, so inclusion criteria should be documented as they would be for a review. (iii) Redefinitions are generated, not retrieved, and should be treated as hypotheses for expert panels. (iv) Hedged claims in the sources tend to be flattened into assertions.

### *2.4 LLMs, embeddings and scale development*

*Automatic item generation.* Götz et al. (2024) built a GPT-2-based Psychometric Item Generator (PIG) and reported that a Big Five scale assembled from machine-authored items showed reliability and structural and predictive validity comparable to established measures (see Marmolejo-Ramos et al., 2025, for a recent validation of the PIG approach). Hommel et al. (2022) fine-tuned a transformer to generate construct-specific measurement items. Russell-Lasalandra et al. (2026) combined LLM generation with network psychometrics in AI-GENIE; Monte Carlo evaluation across five LLMs demonstrated item stability of at least 90% for the better models, and scales tested in five nationally representative US samples (total $N = 4,964$) showed structural validity comparable to expert-developed scales. These studies demonstrate the potential of LLMs to generate candidate measurement items, although their suitability and the validity of resulting scales must be established through systematic selection and empirical evaluation.

*Detecting jingle and jangle.* Wulff and Mata (2025) used semantic embeddings to analyse 4,452 items across 459 scales, examining relationships between item content, scale content and construct labels. Their analysis identified 340 potential jingle and 164 potential jangle cases and proposed a more parsimonious taxonomy of psychological constructs. This provides a particularly relevant application of AI to construct precision: identifying potential conceptual overlaps and inconsistencies that researchers can subsequently examine and resolve through theoretical judgement.

*Predicting item correlations from text.* In a registered report, Hommel and Arslan (2025) showed that an LLM could infer psychometric relationships between items and scales from wording alone, achieving validation accuracy of .59 for correlations between novel items and .84 for scale reliabilities and scale correlations in the preregistered validation. However, the model sometimes predicted a positive relation where the empirical correlation was negative, a limitation particularly relevant to reverse-keyed items. Schoenegger et al. (2025) found that models outperformed most human predictors of personality item correlations and reported evidence of training-data contamination on their test set. *Predicting item correlations from text.* Hommel and Arslan (2025) demonstrated in a registered report that LLMs can estimate psychometric relationships directly from item wording, obtaining validation accuracies of .59 for novel item correlations and .84 for scale correlations and reliabilities. Nonetheless, the model occasionally forecasted positive relationships when empirical correlations were negative—a significant drawback for reverse-coded items. Although Schoenegger et al. (2025) observed that models surpassed most human raters at predicting personality item correlations, they highlighted potential training-data contamination on the evaluation set. Consequently, while LLMs offer valuable initial projections of expected psychometric structures, they cannot replace empirical data collection.

*Synthetic respondents.* Prompting LLMs with demographic backstories allows them to emulate certain subgroup response patterns (Argyle et al., 2023). However, administering standard personality, values, and moral inventories directly to language models raises unresolved questions regarding assessment reliability and validity (Pellert et al., 2024). This issue aligns with Lin's (2026) dual-validity framework, which warns against treating LLM response patterns as valid indicators of psychological constructs without verifying both measurement validity and inferential validity. Synthetic respondents are therefore best suited for pre-testing questionnaire items to detect ambiguous phrasing or formatting flaws, rather than serving as substitutes for human samples in scale calibration, norming, or confirmatory hypothesis testing.

Taken together, these applications suggest a potential AI-assisted scale-development pipeline, progressing from a documented theoretical corpus and an explicit, source-grounded construct definition to expert critique, LLM-generated candidate items, embedding-based screening for semantic redundancy and conceptual overlap, text-based predictions of expected psychometric relationships, synthetic-respondent pre-testing of questionnaire wording, human content-validity assessment and empirical validation. AI can accelerate several stages of this process, but the theoretical justification of the construct and the empirical validation of the resulting measurement instrument remain indispensable. A schematic of this proposed pipeline is shown in Figure 1.

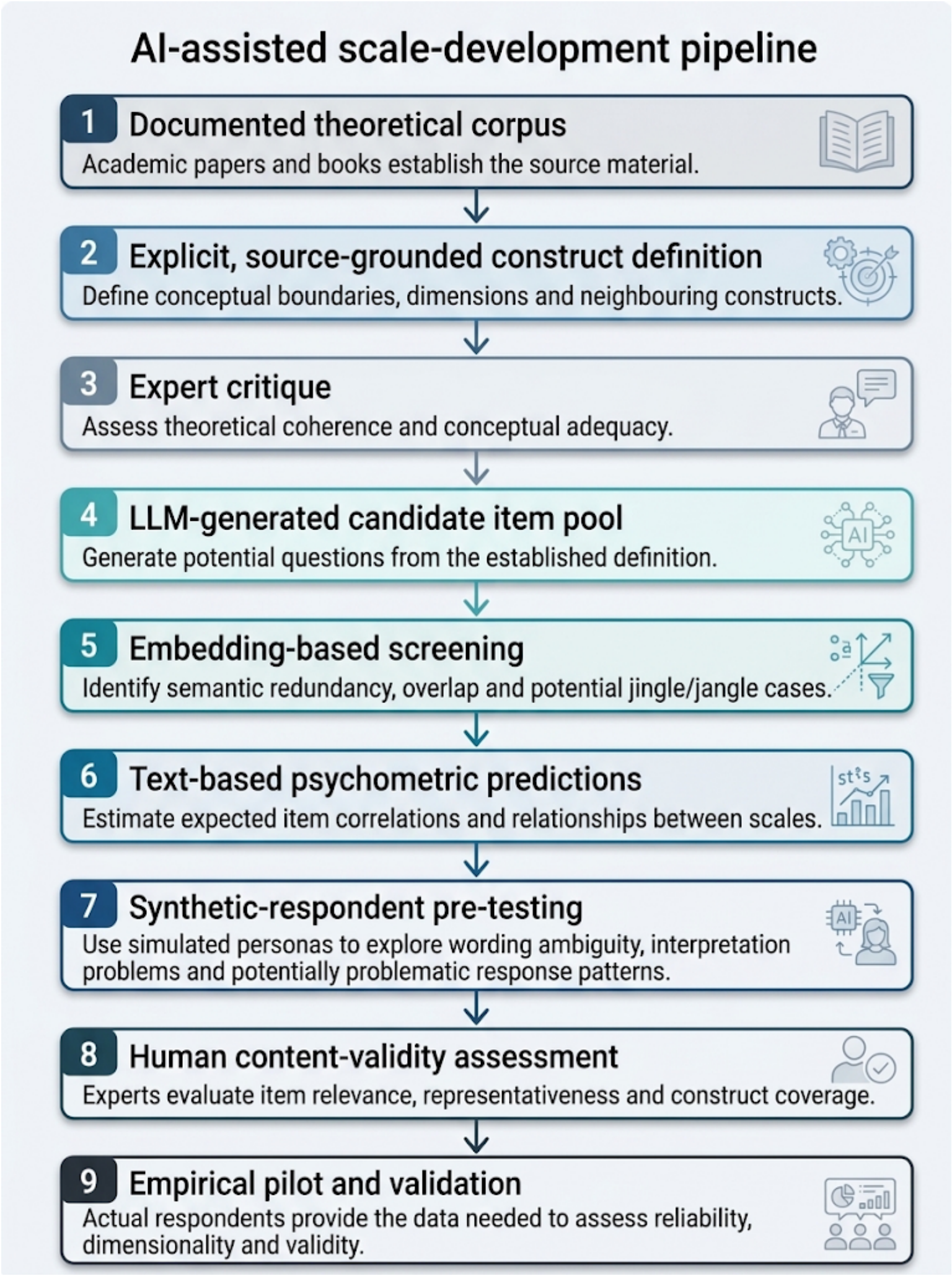

*Figure 1.* Schematic representation of an AI-assisted scale-development pipeline progressing from theoretical grounding to empirical evaluation.

## 3. AI for Data Modelling

### *3.1 Vibe modelling*

Marmolejo-Ramos et al. (2026) introduce *vibe modelling* as an extension of vibe coding, the conversational co-development of code with an LLM (Sarkar & Drosos, 2025). Vibe modelling is a dialogical workflow in which statistical reasoning proceeds through iterative prompts, critical evaluation and refinement, with emphasis on model formulation, assumptions and interpretation over syntax. The authors argue that this may reduce statistics anxiety and lower the entry barrier to implementing statistical models in the R language.

The paper reports capability benchmarks for one assistant, Julius AI (*https://julius.ai*). On a statistics literacy test it answered 32 of 37 items correctly (86.5%), against a student mean of 59.7%, with every error on a figure-based item. On the QRData benchmark (Liu et al., 2024) it scored 78.6% on statistical questions and 54.5% on causal ones. In a worked demonstration on the many-analysts red-card dataset (Silberzahn et al., 2018), the dialogue moved from a requested Welch *t*-test, which the assistant flagged as unsuitable for rare, zero-heavy counts, through Poisson and zero-inflated Poisson models to logistic regression.

The authors’ own caveats are instructive. The assistant initially proposed overly simple specifications, shifted modelling strategy across prompts and sometimes produced uneven output; convergence depended on user steering; and fluent code can obscure unresolved assumptions. The demonstration also did not fit the mixed models that the hierarchical structure of the data calls for, and the pedagogical benefit remains an open empirical question. The central risk is a garden of forking paths traversed at machine speed: each specification responds to the previous diagnostics, which is legitimate exploration and invalid if reported as confirmatory. Four safeguards address this: preregister the estimand, keep the transcript, ask the assistant to argue against its own recommendation, and re-run the final models locally from a clean script. This position matches the view expressed at a National Academies workshop that generative AI is best treated as an assistant for coding and ideation and that theory should drive questions and methods (National Academies of Sciences, Engineering, and Medicine [NASEM], 2025).

### *3.2 Sensitive data, route one: synthetic-data platforms*

The first route to modelling sensitive data with AI assistance is to generate a synthetic version of the dataset and work on that. Table 2 lists representative tools. The distinction that matters most is deployment: local tools such as synthpop (Nowok et al., 2016) and the Synthetic Data Vault (Patki et al., 2016) keep the real data on the researcher's machine, whereas hosted platforms require the real data to be uploaded, which calls for ethics approval and a data-processing agreement.

**Table 2**

*Representative Synthetic-Data Generators*

| Tool | Deployment | Licence | Notes (as checked November 2026) |
| --- | --- | --- | --- |
| synthpop (Nowok et al., 2016) | Local (R) | Open source | Tree-based and parametric synthesis with utility measures; designed for disclosure control |
| Synthetic Data Vault (Patki et al., 2016) | Local (Python) | Source-available | Gaussian copula and deep generative synthesisers with evaluation metrics |
| MOSTLY AI | Hosted; local SDK | Commercial; SDK open source | Reports of the company's 2026 status conflict; verify before use |
| Gretel | Hosted | Commercial | Acquired by NVIDIA in March 2025 |
| Tonic.ai, YData, Syntho | Hosted or on-premises | Commercial | Operating according to 2025–2026 listings; not independently verified |

*Note.* Ownership and terms in this market change quickly. Hosted deployment means the original data leave the institution.

Synthetic data are not automatically anonymous. Stadler et al. (2022) tested five generative models and concluded that synthetic data either fail to prevent inference attacks or fail to retain utility, with a trade-off that is hard to predict. Randomly chosen records were well protected and outliers were not. In psychological datasets the outliers are often the clinically interesting cases. In Australia, sending identifiable or re-identifiable data to an external service is a disclosure that requires consent or ethics approval under the National Statement (National Health and Medical Research Council et al., 2023), and researchers should confirm which enterprise tools their institution has approved before entering research data.

### *3.3 Sensitive data, route two: simulate from a description*

The second route keeps the raw data local. The researcher describes the dataset in a prompt, giving variable names, types, ranges, distributions, missingness, dependence and group structure, and asks the LLM to produce a synthetic version. Presenters at the National Academies workshop made related points: simulate data to prototype analyses before fieldwork, and use synthetic data to pre-test analyses before entering a secure enclave (NASEM, 2025).

Two variants of this route differ sharply. In the first, the LLM emits rows directly. The evidence, all from preprints, is discouraging. Barr, Rozman, and Guo (2025) found that zero-shot generation preserved means and correlations on small benchmarks but retained distributional shape less well. Barr, Guo, and Sezgin (2025) repeated a generation ten times and a target correlation of .57 came back between .18 and .77. Xu et al. (2024) attribute such failures to autoregressive, order-dependent generation. Row-emitted data tend to be too clean, unstable across runs and weak in the tails.

In the second variant, the LLM writes simulation code rather than generating individual observations directly. This is generally the preferable approach because the data-generating process is explicit, seeded, auditable and scalable. The resulting code can generate synthetic datasets that approximate the characteristics described by the researcher, providing a sandbox for prototyping analyses and testing workflows. Moreover, because the generating parameters are known, the simulated data also provide a means of assessing parameter recovery. Appendix 1 gives a worked example.

### *3.4 Sensitive data, route three: preparing code to run locally*

Like route two, this route keeps the raw data local and relies on a description of the dataset. However, rather than asking the LLM to generate synthetic data, the researcher asks it to prepare analysis code (in Python or R) that can be executed locally on the actual dataset. The description provided to the LLM typically includes the dataframe structure, variable names, types and measurement levels, but need not disclose the data's empirical distributions or specific values.

Although some LLMs lack a built-in R or Python interpreter, most can generate scripts in either language. The researcher can then inspect, modify and execute the generated code in their own environment, without exposing the underlying data to the LLM.

This route requires sufficient statistical and programming knowledge to evaluate the generated scripts and their results. In that sense, it places the researcher in a position of greater control and responsibility: the LLM helps prepare the analytical tools, but the researcher remains responsible for determining whether they are appropriate and correctly implemented.

## 4. AI for Reviewing One's Own Work and That of Peers

### *4.1 Evidence on LLMs as reviewers*

Liang, Zhang, et al. (2024) feedback generated by GPT-4 with human peer reviews of 3,096 papers from *Nature*-family journals and 1,709 papers from the ICLR conference. The overlap between GPT-4 and human comments was 30.85% and 39.23% respectively, broadly comparable with the overlap between two human reviewers (28.58% and 35.25%). In a survey of 308 researchers, 57.4% rated the AI-generated feedback helpful or very helpful. However, the authors also noted that the feedback was often generic and less effective in evaluating methodological aspects.

Three findings qualify the promise of LLM-assisted reviewing. First, LLM use in peer review is already widespread: Liang, Izzo, et al. (2024) estimated that between 6.5% and 16.9% of review text at major AI conferences had been substantially modified by LLMs. Second, AI-assisted reviews may be more lenient: Latona et al. (2024) estimated that at least 15.8% of ICLR 2024 reviews were AI-assisted, that the AI-assisted review gave the higher score in 53.4% of matched pairs, and that receiving one raised a paper's probability of acceptance by 3.1 percentage points. Third, LLM-based reviewing is vulnerable to manipulation: Lin (2025) identified 18 preprints containing hidden instructions to AI reviewers, such as a request for a positive review only. More broadly, LLM reviewers appear less reliable when assessing novelty and significance or judging whether a study’s design adequately addresses its research question.

Automated reviewers built into autonomous research systems appear to exhibit a similar pattern. Lu et al. (2026) report that their Automated Reviewer predicted conference acceptance decisions with balanced accuracy of 69% for papers from 2017 to 2024 and 66% for papers from 2025, whose publication postdated the model’s knowledge cutoff. The latter result was comparable to the balanced accuracy of 66% for human reviewers in the NeurIPS 2021 consistency experiment. However, similar overall accuracy masks important differences in error patterns. The Automated Reviewer's false-positive rate was 45% to 52% against 17% for human reviewers, and its false-negative rate was 17% against 52%. Thus, the system was substantially more likely than human reviewers to recommend acceptance of papers that were ultimately rejected, while being less likely to reject papers that were accepted. This pattern is consistent with the leniency reported by Latona et al. (2024). Agreement between LLM reviewers cannot be assumed either. In a preprint, Ravideshik and Kejriwal (2026) had three frontier models review the same 75

AI-generated papers; two agreed closely ($\rho = .907$) and the third agreed with them only weakly ($\rho \approx .32$), suggesting that different models may apply substantially different evaluative criteria.

Deterministic checkers have the stronger record for error detection. *statcheck* (*https://statcheck.com*) recomputes $p$ values from reported test statistics (Nuijten et al., 2016) and the GRIM (Granularity-Related Inconsistency of Means) test checks whether reported means are possible given the sample size (Brown & Heathers, 2017). LLM-based error-detection services exist, but no peer-reviewed accuracy data for them could be verified for this review.

### *4.2 Confidentiality: what has changed and what has not*

It is sometimes argued that concerns about uploading documents to AI platforms have diminished because AI assistants are now built into word processors and PDF readers and because some journals supply AI assistants to reviewers. This development has reduced certain risks, but it has not eliminated the underlying confidentiality concerns. For example, Microsoft states that prompts, responses and data accessed through Microsoft 365 Copilot are not used to train foundation models (Microsoft, 2026), and Adobe states that documents sent to Acrobat AI Assistant are not used for training and are deleted after 12 hours (Adobe, 2026). These safeguards reduce the risks associated with model training and data retention.

Publisher and funder policies, however, address a broader issue than model training or data retention: the disclosure of confidential material to unauthorised third parties. Many continue to prohibit such disclosure (Table 3). The American Psychological Association states that editors and reviewers may not enter material from submitted manuscripts into generative AI because doing so breaches the confidentiality of peer review (American Psychological Association, n.d.). The January 2026 update of the ICMJE Recommendations requires reviewers to follow the journal’s policy and not to upload manuscripts to AI technologies where confidentiality cannot be assured (International Committee of Medical Journal Editors [ICMJE], 2026). Elsevier extends its prohibition to tools described as private (Elsevier, 2026). One explicitly authorised alternative is an AI assistant provided by the publisher within its own peer-review platform; Frontiers’ AIRA is a prominent example (Frontiers, n.d.). The position is different when researchers use AI to examine their own manuscripts, data or code, provided they have the authority to share these materials and no third-party confidentiality or data-protection obligations apply. In such cases, the confidentiality objection is substantially reduced, making a forensic co-reviewer particularly useful (see below).

**Table 3**

*Policies on Reviewers' Use of Generative AI*

| Body | Position | Source |
| --- | --- | --- |
| Elsevier | Manuscripts or any information from them must not be uploaded to AI tools, even those described as private. Limited support for report language and background research is permitted if confidentiality is maintained. | Elsevier (2026) |
| Springer Nature | Public or unsecured AI tools must not receive manuscript content. Limited use of secure or institutionally approved tools may be acceptable, depending on data protections and the proposed use. AI must not replace independent expert judgement, and its use should be declared. | Publisher policy page |
| Wiley | No manuscript upload. AI may be used to polish the reviewer's own report, with disclosure to the editor. | Publisher policy page |
| Taylor & Francis | No manuscript upload, AI analysis or summarisation of submitted work, or AI-generated review reports. Language improvement of a completed report is permitted; translation is not. | Publisher policy page |
| IOP Publishing | AI may be used for language refinement and translation of completed reports only. Manuscript content must not be uploaded, and AI must not analyse or evaluate the manuscript. | IOP Publishing (n.d.) |
| American Psychological Association | Submitted manuscript materials must not be entered into generative AI. Limited support with language, organisation and related research is permitted without disclosing confidential material; use should be disclosed. | APA (n.d.) |
| ICMJE | Reviewers must follow journal policy or obtain permission before using AI. Uploading is prohibited where confidentiality cannot be assured unless explicitly permitted by the journal; AI use should be disclosed. | ICMJE (2026) |
| National Institutes of Health | Generative AI is prohibited for analysing NIH grant applications and formulating peer-review critiques. Sharing application content or original concepts with online generative AI tools violates confidentiality requirements. | NIH (2023) |
| Australian Research Council | From 28 April 2026, assessors may use AI only for grammar, spelling, formatting and readability of assessments they have drafted themselves, subject to the policy's scope. | NHMRC (2026) |
| National Health and Medical Research Council | From 28 April 2026, reviewers may use AI to refine their own comments, but not to evaluate, critique or score applications. Confidentiality safeguards apply. | NHMRC (2026) |

| Body | Position | Source |
| --- | --- | --- |
| Frontiers | Publisher-provided AIRA is an integrated automated screening and research-integrity system, not a reviewer-controlled report-writing assistant. Human reviewers remain responsible for scientific assessment. | Frontiers (n.d.) |

*Note.* Policies as checked in November 2026. Positions marked “publisher policy page” were taken from the publisher’s current AI policy and should be confirmed for the specific journal. APA = American Psychological Association; ICMJE = International Committee of Medical Journal Editors; NHMRC = National Health and Medical Research Council; NIH = National Institutes of Health.

### *4.3 The pedantic, forensic co-reviewer*

The value of AI in reviewing lies in a style some human reviewers already practise: systematically checking a manuscript for internal consistency and verifiable errors rather than primarily evaluating its framing or contribution. Researchers behind tools such as *statcheck* and GRIM exemplify this approach, and AI can extend it at relatively low cost to tasks whose results can be independently verified against the manuscript or its supporting materials. Suitable tasks include recomputing statistics, degrees of freedom and $p$ values; checking that sample sizes agree across the abstract, method, tables and degrees of freedom; applying GRIM to means on integer scales; auditing adherence to reporting guidelines; matching citations to the reference list and resolving DOIs; confirming that shared code reproduces each reported number; and flagging claims stronger than the tests that support them. By contrast, assessments of novelty, significance and overall acceptability require substantive scholarly judgement and should not be delegated to AI. Researchers must independently verify every AI-generated flag, inspect documents for hidden text or embedded instructions before processing them, and disclose AI use in accordance with the relevant journal or funder policy.

This division of labour aligns with the three-tier governance framework proposed by Islamaj et al. (2026), based on a synthesis of publisher policies, user surveys and empirical evaluations from 2023 to 2026. Their framework distinguishes automated verification for bounded, benchmarkable checks (e.g., reporting compliance, citation integrity and numerical consistency), supervised analytical assistance requiring independent human verification (e.g., claim–evidence mapping and flagging inconsistencies) and human-led judgement for evaluative decisions such as novelty, methodological validity, ethical adequacy and final recommendations. Crucially, they separate a capability boundary that may shift as models improve from a non-transferable accountability boundary that remains human, emphasising closed environments, explicit disclosure and longitudinal auditing to guard against systemic risks such as score inflation, homogenisation of critique, automation bias and reviewer deskilling.

## 5. Future Directions

### *5.1 Autonomous “AI Scientist” systems*

Sakana AI's AI Scientist generates research ideas, writes code, runs experiments, analyses the results, writes the manuscript and reviews it (Lu et al., 2024, 2026). It runs in two modes: a template-based mode that starts from human-provided code, and a template-free mode that uses agentic tree search for more open-ended exploration (Yamada et al., 2025). In the test reported by Lu et al. (2026), three manuscripts generated by the template-free system were submitted to the peer-review process of a workshop at ICLR 2025, with the approval of the conference leadership, the workshop organisers and an institutional review board, and with reviewers informed that some submissions were AI-generated. One manuscript received scores of 6, 7 and 6, above the workshop's average acceptance threshold. The other two did not meet the bar. All three were withdrawn after review under a protocol fixed in advance.

The authors' own interpretation of this result is restrained. The workshop accepted 70% of submissions, against 32% for the main conference. The three submissions were selected by the team for topic fit, correct implementation and formatting, and the team's internal review concluded that none met the standard of a main-conference paper. The failure modes the authors list include naive or underdeveloped ideas, incorrect implementations, weak methodological rigour and hallucinations such as inaccurate citations. They also report that paper quality, as judged by their automated reviewer, increased with newer foundation models and with the compute allocated to each paper, so present limits should not be assumed to be permanent. Most of the authors are employees of or consultants for the company that built the system, a potential competing interest that the authors disclose. Other systems, such as Google's AI co-scientist (Gottweis et al., 2025), are designed from the outset for hypothesis generation with scientists in the loop.

Independent evaluations are sobering (Table 4). Beel et al. (2025) ran the AI Scientist and found that 5 of 12 experiments (42%) failed because of coding errors, that the novelty check labelled established ideas as novel, that manuscripts cited a median of five mostly outdated sources, and that 4 of 7 generated papers (57%) contained hallucinated or incorrect numbers, including one logically impossible result caused by a baseline that had not been re-run.

A broader comparison points the same way. In a preprint, Ravideshik and Kejriwal (2026) ran four frameworks (both versions of the AI Scientist, CycleResearcher and Data-to-Paper) on the same 15 research proposals and had three LLM reviewers score the 60 resulting papers on a scale from 1 to 5, alongside 15 benchmark papers produced by a commercial autonomous system. Mean scores for the four frameworks ranged from 1.00 to 1.87, close to the floor of the scale, against 2.14 to 2.47 for the benchmark papers. Generation took between 10 and 88 minutes and cost between US$9 and US$26 per paper. The authors conclude that these frameworks may not yet be suitable for producing publication-quality research without substantial human oversight. Two cautions apply. The study used no human reviewers, so it inherits the limits of LLM reviewing described in Section 4.1, and the benchmark system's own papers also scored in the lower half of the scale. Even so, scores close to the floor, assigned by reviewers that tend towards leniency, are informative; the low cost per paper also shows why Lu et al. (2026) identify the potential for overwhelming peer review as a risk. For psychology there is an additional concern: an AI scientist trained on the published literature may not merely reproduce its publication bias, but also perpetuate and amplify it in the research it generates.

**Table 4**

*Evaluations of Autonomous AI Scientist Systems*

| Source | Design | Main result | Evidence type |
| --- | --- | --- | --- |
| Lu et al. (2026) | Three AI-generated manuscripts submitted to an ICLR 2025 workshop; 43 papers reviewed | One scored 6, 7 and 6, above the acceptance threshold; two did not. Workshop acceptance rate 70% | Peer-reviewed; authored by the developers |
| Beel et al. (2025) | Independent run of the AI Scientist | 5 of 12 experiments failed; 4 of 7 papers held hallucinated or incorrect numbers; median of 5 citations | Peer-reviewed, independent |
| Ravideshik & Kejriwal (2026) | Four frameworks on 15 proposals; 60 papers scored by three LLM reviewers | Mean scores 1.00–1.87 on a 1–5 scale; commercial benchmark papers 2.14–2.47 | Preprint, independent; no human reviewers |

*Note.* ICLR = International Conference on Learning Representations. All AI-generated workshop submissions in Lu et al. (2026) were withdrawn after review under a pre-established protocol.

### *5.2 The AI ghostwriter: less writing, more research*

One of the most consequential applications of generative AI in research may be its capacity to act as a scientific ghostwriter. Writing is an essential but often disproportionately time-consuming part of research: researchers must translate their ideas, theoretical assumptions, methodological decisions, analyses and interpretations into a coherent manuscript, a process that can consume considerable time and cognitive effort that might otherwise be devoted to conducting research. Rather than delegating these intellectual tasks to AI, researchers can use LLMs to substantially accelerate the work of communicating them. The researcher supplies the scientific content—research questions, arguments, methodological choices, results, interpretations, notes and relevant sources—while the LLM helps organise, develop, articulate and refine that material into manuscript-ready prose. This can extend across the entire writing process, from developing an outline and drafting sections to restructuring arguments, improving transitions, generating alternative formulations, editing complete passages and critically reviewing the coherence of the manuscript.

This approach is consistent with Lin's (2025a) framework for human–AI collaborative writing, which identifies outlining, drafting and editing as complementary stages of AI assistance. Lin argues that these interactions can improve writing productivity and quality through cognitive offloading, which frees researchers from some of the mechanical and linguistic demands of writing, and imaginative stimulation, through which AI-generated alternatives and perspectives can help develop and communicate ideas. Importantly, this is not simply automated proofreading: LLMs can transform fragmented notes, preliminary arguments and technical descriptions into coherent prose while allowing researchers to retain control over the underlying scientific content. Experimental evidence from professional writing tasks also suggests substantial productivity gains. In a study involving 453 college-educated professionals, Noy and Zhang (2023) found that ChatGPT reduced task-completion time by 40% and increased output quality by 18%. Although these findings concern professional writing tasks rather than scientific manuscripts, they provide an indication of the potential productivity benefits. For researchers, reducing the time spent translating scientific work into written form could allow more effort to be directed towards research design, data collection, analysis and theoretical development.

The distinction between AI-assisted writing and AI-generated science must nevertheless remain explicit. Researchers must provide and critically evaluate the intellectual substance of the work, including its theoretical rationale, methodological decisions, interpretation of results and conclusions. AI-generated prose must be checked against the underlying analyses, source documents and actual research decisions; it must not introduce unsupported claims, alter the meaning of results or fabricate references. In particular, every cited source must be opened and checked to confirm both its existence and its support for the associated claim. Recent evaluations illustrate why this verification is necessary. Venkit et al. (2026) found substantial problems with the reliability of citations and the evidential support they provided in outputs from deep-research systems. Rao et al. (2026), in a separate preprint, reported that approximately 3% to 13% of citation URLs generated by commercial models and deep-research agents were hallucinated. These findings concern different problems: a reference may be genuine but fail to support the claim attached to it, or the cited URL itself may be fabricated. Accordingly, researchers should verify both the bibliographic details and the evidential relevance of every reference. The AI tool, version and date of use should also be recorded, and its contribution disclosed in accordance with journal policies. The goal is not to have AI conduct the research and write the paper, but to have researchers conduct the research and use AI to communicate it more effectively, efficiently and rigorously.

### *5.3 Application to Monte Carlo simulation studies*

Simulation studies that compare statistical tests are particularly well suited to the human-directed model because the truth is known and the results can be checked against it. The ADEMP framework of Morris et al. (2019), which structures a simulation study around its aims, data-generating mechanisms, estimands, methods and performance measures, is a ready-made template for an LLM. Siepe et al. (2024) reviewed 321 articles in three methodological journals in psychology, found that many simulation studies omit Monte Carlo uncertainty and reproducible code, and provided a preregistration template built on ADEMP.

A workable procedure has five steps.

1. The researcher writes the ADEMP specification: the design factors (sample size, skewness and kurtosis, variance ratio, tail weight), the estimands, the tests compared and the performance measures, including type I error, power, bias and coverage.
2. The LLM drafts code one ADEMP section at a time, and the researcher reviews each data-generating function before the next is requested.

3. Verification precedes scaling. Check type I error under the null first. Compare results with analytical benchmarks where they exist, such as the exact *t*-test under normality and equal variances. Confirm that generated moments match their theoretical values. Re-implement the generator and one test independently and compare their results using identical seeds. Record seeds using parallel-safe random-number streams, and set the number of replications based on Monte Carlo standard-error targets.
4. The LLM drafts job scripts for the computing cluster, and the researcher checks memory and time requests and confirms that results are written atomically.
5. Results are reported with dot plots of performance by condition, with replications or conditions overlaid and bootstrap or Monte Carlo intervals, and with code, seeds and session information archived.

No peer-reviewed study was found that systematically evaluates LLM-generated statistical simulation code. Given the failure rates reported for autonomous systems, unverified simulation code poses a real hazard, and systematic evaluations of the human-directed approach in Monte Carlo simulation studies would fill a gap in the literature.

## 6. Practical Recommendations

Table 5 summarises the recommendations that follow from the evidence reviewed in this paper.

**Table 5**

*Checklist for Using AI in Psychological Research*

| Task | Recommendation |
| --- | --- |
| Searching | Never use an AI tool as the only search; use it to supplement database searching and report its use |
| Extraction | Use AI as a second extractor and adjudicate disagreements; expect weakness on effect sizes and nuanced variables |
| Construct definition | Document the corpus; treat AI-generated redefinitions as hypotheses for expert review |
| Item development | Move from an AI item pool to human content review, redundancy checks and empirical validation; do not calibrate on synthetic respondents |
| Modelling | Use conversational modelling for exploration; preregister estimands, keep transcripts and re-run final models locally |
| Sensitive data | Prefer metadata-to-code simulation with a check table and parameter recovery; if synthesising, use local tools and assume outliers are unprotected |
| Reviewing others | Do not place confidential manuscripts or grant applications in AI tools unless the publisher or funder provides or authorises them |

| Task | Recommendation |
| --- | --- |
| Reviewing one's own work | Run deterministic checks and an LLM forensic pass before submission and verify each flag |
| Research-mode drafting | Open every citation and confirm it supports the claim; record tool, version and date |
| Simulation studies | Supply an ADEMP template; verify type I error under the null, analytical benchmarks, an independent re-implementation and seeds before scaling up |

## 7. A conceptual framework of human–AI collaboration in scientific research

The practical recommendations in the preceding section address specific applications of AI in psychological research. However, the rapidly evolving capabilities of AI systems call for a more general principle to guide decisions about when and how to use them. We propose that the appropriate allocation of scientific tasks between humans and AI should depend primarily on the extent to which AI-generated outputs can be independently evaluated and the level of human oversight needed to ensure their reliability. When outputs can be checked against independent sources of evidence, such as original documents, empirical data, executable code, known parameters or established standards, AI can undertake substantial portions of the work. When tasks require more substantive scientific judgement, or when undetected errors could seriously compromise research decisions, conclusions or integrity, human direction and evaluation become increasingly important. Table 6 translates this principle into three broad categories of research tasks, illustrating the corresponding roles of AI and researchers.

**Table 6**

*Mapping human–AI collaboration across research tasks according to verifiability*

| Type of task | Examples in psychological research | Appropriate AI role | Essential human responsibility |
| --- | --- | --- | --- |
| **Highly verifiable** | Statistical calculations, simulation code, reference checking, data extraction, reporting-guideline compliance | Perform, automate and systematically check tasks | Independently verify outputs against data, code, source documents or established standards. Apply particularly rigorous checks when errors could affect scientific conclusions. |
| **Partially verifiable** | Construct refinement, item generation, literature synthesis, interpretation of statistical results, drafting research reports and manuscripts, manuscript critique | Generate alternatives, organise and synthesise evidence, draft and refine text, identify inconsistencies and flag potential problems | Evaluate conceptual adequacy, completeness, interpretation and relevance. Check factual claims against original sources, analyses and research records, and ensure that the argument and conclusions accurately represent the research. |
| **Primarily judgement-dependent** | Establishing theoretical importance, determining novelty, selecting research questions, evaluating scientific significance and deciding whether conclusions are theoretically warranted | Offer suggestions, alternative perspectives and supporting analyses | Retain primary responsibility for substantive decisions and scientific judgement, particularly where errors could fundamentally affect the direction or conclusions of research. |

These categories should be understood as points along a continuum rather than mutually exclusive types of research activity. Indeed, a single research task may involve components that differ substantially in their verifiability and the judgement they require. For example, in construct development, AI can extract and compare definitions from theoretical sources, identify semantic similarities and generate candidate formulations, but researchers must ultimately determine the construct's conceptual boundaries and theoretical adequacy. Similarly, in scientific writing, AI can draft and refine manuscript sections based on researcher-provided material, while researchers remain responsible for the accuracy of factual claims, the coherence of the argument and the interpretation of findings. The framework therefore applies not only to the allocation of entire tasks, but also to the different components of those tasks. Its purpose is not to prescribe a fixed division of labour, but to help researchers determine where AI can contribute most effectively, what needs to be independently verified and which decisions must remain under human control. This continuum parallels the distinction drawn by Islamaj et al. (2026) in peer review between a capability boundary that may evolve as AI improves and a non-transferable accountability boundary that remains firmly human.

## 8. Limitations

The evidence base is uneven. It is strongest for the limits of LLM-based literature search, for embedding-based psychometrics and for publisher and funder policies, examined using primary sources. It is weakest for LLM-generated tabular data and for LLM-based error-detection services, where the available material consists mostly of preprints or vendor claims, and several widely quoted figures are based on very small samples. Tools, ownership and terms of service can change within months, so product-specific statements should be re-checked before they are relied on. No independent quantitative evaluations of comparable quality were located for several popular tools, including Consensus, SciSpace, Scite and the deep-research modes of general chatbots; accordingly, no claims are made about their accuracy.

## 9. Conclusion

Across construct definition, data modelling, reviewing and the conduct of research itself, the same pattern holds. AI tools are useful as fast, pedantic assistants whose work a human expert directs and checks, and they are not yet reliable as autonomous searchers, analysts, reviewers or scientists. The practical question for a psychological researcher is therefore less whether to use AI than whether the output of a particular task can be independently verified. Where it can, as with extraction against source documents, simulation code against known parameters and manuscripts against reporting checklists, AI assistance is defensible and efficient. Where it cannot, the responsibility for judgement, validation and accountability remains with the researcher.

## Declarations

*Use of generative AI.* A generative AI assistant (Claude, Anthropic) was used under the author's direction to search for and summarise sources and to draft this manuscript.

*Competing interests.* The authors also authored the vibe-modelling paper discussed in Section 3.1, which acknowledged complimentary access to Julius AI.

*Funding.* No funding supported this work

*Data and code availability.* No new data were generated. The illustrative R code is given in Box 1.

# References

Adobe. (2026). *Adobe Acrobat AI Assistant security fact sheet*. https://www.adobe.com/cc-shared/assets/pdf/trust-center/ungated/whitepapers/doc-cloud/adobe-acrobat-aiassistant-security-fact-sheet.pdf

American Educational Research Association, American Psychological Association, & National Council on Measurement in Education. (2014). *Standards for educational and psychological testing*. American Educational Research Association.

American Psychological Association. (n.d.). *APA Journals policy on generative AI: Additional guidance*. https://www.apa.org/pubs/journals/resources/publishing-tips/policy-generative-ai

Argyle, L. P., Busby, E. C., Fulda, N., Gubler, J. R., Rytting, C., & Wingate, D. (2023). Out of one, many: Using language models to simulate human samples. *Political Analysis, 31*(3), 337–351. https://doi.org/10.1017/pan.2023.2

Barr, A. A., Guo, E., & Sezgin, E. (2025). *Zero-shot generation of synthetic neurosurgical data with large language models* [Preprint]. arXiv. https://arxiv.org/abs/2502.09566

Barr, A. A., Rozman, R., & Guo, E. (2025). *Generative adversarial networks vs large language models: A comparative study on synthetic tabular data generation* [Preprint]. arXiv. https://arxiv.org/abs/2502.14523

Beel, J., Kan, M.-Y., & Baumgart, M. (2025). Evaluating Sakana's AI Scientist: Bold claims, mixed results, and a promising future? *ACM SIGIR Forum, 59*. https://arxiv.org/abs/2502.14297

Bernard, N., Sagawa, Y., Jr., Bier, N., Lihoreau, T., Pazart, L., & Tannou, T. (2025). Using artificial intelligence for systematic review: The example of Elicit. *BMC Medical Research Methodology, 25*, Article 75. https://doi.org/10.1186/s12874-025-02528-y

Bianchi, J., Hirt, J., Vogt, M., & Vetsch, J. (2025). Data extractions using a large language model (Elicit) and human reviewers in randomized controlled trials: A systematic comparison. *Cochrane Evidence Synthesis and Methods, 3*(4), Article e70033. https://doi.org/10.1002/cesm.70033

Boateng, G. O., Neilands, T. B., Frongillo, E. A., Melgar-Quiñonez, H. R., & Young, S. L. (2018). Best practices for developing and validating scales for health, social, and behavioral research: A primer. *Frontiers in Public Health, 6*, Article 149. https://doi.org/10.3389/fpubh.2018.00149

Brown, N. J. L., & Heathers, J. A. J. (2017). The GRIM test: A simple technique detects numerous anomalies in the reporting of results in psychology. *Social Psychological and Personality Science, 8*(4), 363–369. https://doi.org/10.1177/1948550616673876

Clark, L. A., & Watson, D. (1995). Constructing validity: Basic issues in objective scale development. *Psychological Assessment, 7*(3), 309–319. https://doi.org/10.1037/1040-3590.7.3.309

Clark, L. A., & Watson, D. (2019). Constructing validity: New developments in creating objective measuring instruments. *Psychological Assessment, 31*(12), 1412–1427. https://doi.org/10.1037/pas0000626

Cooper, H., Hedges, L. V., & Valentine, J. C. (Eds.). (2009). *The handbook of research synthesis and meta-analysis* (2nd ed.). Russell Sage Foundation.

Demszky, D., Yang, D., Yeager, D. S., Bryan, C. J., Clapper, M., Chandhok, S., Eichstaedt, J. C., Hecht, C., Jamieson, J., Johnson, M., Jones, M., Krettek-Cobb, D., Lai, L., JonesMitchell, N., Ong, D. C., Dweck, C. S., Gross, J. J., & Pennebaker, J. W. (2023). Using large language models in psychology. *Nature Reviews Psychology, 2*(11), 688–701. https://doi.org/10.1038/s44159-023-00241-5

Elsevier. (2026). *Generative AI policies for journals*. https://www.elsevier.com/about/policies-and-standards/generative-ai-policies-for-journals

Flake, J. K., & Fried, E. I. (2020). Measurement schmeasurement: Questionable measurement practices and how to avoid them. *Advances in Methods and Practices in Psychological Science, 3*(4), 456–465. https://doi.org/10.1177/2515245920952393

Flemyng, E., Noel-Storr, A., Macura, B., Gartlehner, G., Thomas, J., Meerpohl, J. J., Jordan, Z., Minx, J., Eisele-Metzger, A., Hamel, C., Jemioło, P., Porritt, K., & Grainger, M. (2025). Position statement on artificial intelligence (AI) use in evidence synthesis across Cochrane, the Campbell Collaboration, JBI and the Collaboration for Environmental Evidence 2025. *Cochrane Database of Systematic Reviews*, Article ED000178. https://doi.org/10.1002/14651858.ED000178

Frontiers. (n.d.). *Artificial intelligence*. https://www.frontiersin.org/about/artificial-intelligence

Gottweis, J., et al. (2025). *Towards an AI co-scientist* [Preprint]. arXiv. https://arxiv.org/abs/2502.18864

Götz, F. M., Maertens, R., Loomba, S., & van der Linden, S. (2024). Let the algorithm speak: How to use neural networks for automatic item generation in psychological scale development. *Psychological Methods, 29*(3), 494–518. https://doi.org/10.1037/met0000540

Hagar, N., Agustianto, W., & Diakopoulos, N. (2025). *Not wrong, but untrue: LLM overconfidence in document-based queries* [Preprint]. arXiv.

Hilkenmeier, F., Pelzer, M., Stierle, C., & Fink-Lamotte, J. (2025). Evaluating the AI tool "Elicit" as a semi-automated second reviewer for data extraction in systematic reviews: A proof-of-concept. *Social Science Computer Review*. Advance online publication. https://doi.org/10.1177/08944393251404052

Hommel, B. E., & Arslan, R. C. (2025). Language models accurately infer correlations between psychological items and scales from text alone. *Advances in Methods and Practices in Psychological Science*. https://doi.org/10.1177/25152459251377093

Hommel, B. E., Wollang, F.-J. M., Kotova, V., Zacher, H., & Schmukle, S. C. (2022). Transformer-based deep neural language modeling for construct-specific automatic item generation. *Psychometrika, 87*(2), 749–772. https://doi.org/10.1007/s11336-021-09823-9

International Committee of Medical Journal Editors. (2026). *Recommendations for the conduct, reporting, editing, and publication of scholarly work in medical journals: Use of AI by reviewers*. https://www.icmje.org/recommendations/browse/artificial-intelligence/ai-use-by-reviewers.html

IOP Publishing. (n.d.). *Ethical policies for reviewers*. https://publishingsupport.iopscience.iop.org/

Islamaj, R., Comeau, D. C., Yeganova, L., Tian, S., Kim, W., Lemberger, T., Gashteovski, K., & Lu, Z. (2026). Artificial intelligence for peer review. *Nature Computational Science*. https://doi.org/10.1038/s43588-026-01085-8

Latona, G. R., Ribeiro, M. H., Davidson, T. R., Veselovsky, V., & West, R. (2024). *The AI review lottery: Widespread AI-assisted peer reviews boost paper scores and acceptance rates* [Preprint]. arXiv. https://arxiv.org/abs/2405.02150

Lau, O., & Golder, S. (2025). Comparison of Elicit AI and traditional literature searching in evidence syntheses using four case studies. *Cochrane Evidence Synthesis and Methods, 3*(6), Article e70050. https://doi.org/10.1002/cesm.70050

Liang, W., Izzo, Z., Zhang, Y., Lepp, H., Cao, H., Zhao, X., Chen, L., Ye, H., Liu, S., Huang, Z., McFarland, D. A., & Zou, J. Y. (2024). Monitoring AI-modified content at scale: A case study on the impact of ChatGPT on AI conference peer reviews. *Proceedings of the 41st International Conference on Machine Learning*. https://arxiv.org/abs/2403.07183

Liang, W., Zhang, Y., Cao, H., Wang, B., Ding, D. Y., Yang, X., Vodrahalli, K., He, S., Smith, D. S., Yin, Y., McFarland, D. A., & Zou, J. (2024). Can large language models provide useful feedback on research papers? A large-scale empirical analysis. *NEJM AI, 1*(8). https://doi.org/10.1056/AIoa2400196

Lin, Z. (2025). *Hidden prompts in manuscripts exploit AI-assisted peer review* [Preprint]. arXiv. https://arxiv.org/abs/2507.06185

Lin, Z. (2025a). Techniques for supercharging academic writing with generative AI. *Nature Biomedical Engineering, 9*(4), 426–431. https://doi.org/10.1038/s41551-024-01185-8

Lin, Z. (2026). From prompts to constructs: A dual-validity framework for large language model research in psychology. *Annual Review of Psychology, 78*. Advance online publication. https://doi.org/10.1146/annurev-psych-100925-034807

Liu, X., Wu, Z., Wu, X., Lu, P., Chang, K.-W., & Feng, Y. (2024). *Are LLMs capable of data-based statistical and causal reasoning? Benchmarking advanced quantitative reasoning with data* [Preprint]. arXiv. https://arxiv.org/abs/2402.17644

Lu, C., Lu, C., Lange, R. T., Foerster, J., Clune, J., & Ha, D. (2024). *The AI Scientist: Towards fully automated open-ended scientific discovery* [Preprint]. arXiv. https://arxiv.org/abs/2408.06292

Lu, C., Lu, C., Lange, R. T., Yamada, Y., Hu, S., Foerster, J., Ha, D., & Clune, J. (2026). Towards end-to-end automation of AI research. *Nature, 651*, 914–919. https://doi.org/10.1038/s41586-026-10265-5

Marmolejo-Ramos, F., Rojas-Galeano, S., Ciria, A., & Tejada, J. (2026). Let the vibe be with you: A paradigm shift in statistics education? *Quality & Quantity, 60*, 18389–18412. https://doi.org/10.1007/s11135-026-02898-5

Marmolejo-Ramos, F., Bulut, O., Anunciaçáo, L., Marques, L., Barthakur, A., Kundrat, J., … Tejada, J. (2025). From human artefact to machine output: automating the “art” of psychological measurement. *Journal of Psychology and AI, 1*(1). https://doi.org/10.1080/29974100.2025.2561692

Messeri, L., & Crockett, M. J. (2024). Artificial intelligence and illusions of understanding in scientific research. *Nature, 627*(8002), 49–58. https://doi.org/10.1038/s41586-024-07146-0

Microsoft. (2026). *Data, privacy, and security for Microsoft 365 Copilot*. https://learn.microsoft.com/en-us/microsoft-365/copilot/microsoft-365-copilot-privacy

Morris, T. P., White, I. R., & Crowther, M. J. (2019). Using simulation studies to evaluate statistical methods. *Statistics in Medicine, 38*(11), 2074–2102. https://doi.org/10.1002/sim.8086

National Academies of Sciences, Engineering, and Medicine. (2022). *Human-AI teaming: State-of-the-art and research needs*. National Academies Press. https://doi.org/10.17226/26355

National Academies of Sciences, Engineering, and Medicine. (2025). *Future directions for social and behavioral science methodologies in the next decade: Proceedings of a workshop—in brief*. National Academies Press. https://doi.org/10.17226/29083

National Health and Medical Research Council. (2026). *Ideas Grants 2026 peer review webinar transcript*. https://www.nhmrc.gov.au/about-us/resources/ideas-grants-2026-peer-review-webinar-transcript

National Health and Medical Research Council, Australian Research Council, & Universities Australia. (2023). *National statement on ethical conduct in human research 2023*. National Health and Medical Research Council.

National Institutes of Health. (2023). *The use of generative artificial intelligence technologies is prohibited for the NIH peer review process* (Notice NOT-OD-23-149).

Noy, S., & Zhang, W. (2023). Experimental evidence on the productivity effects of generative artificial intelligence. *Science, 381*(6654), 187–192. https://doi.org/10.1126/science.adh2586

Nowok, B., Raab, G. M., & Dibben, C. (2016). synthpop: Bespoke creation of synthetic data in R. *Journal of Statistical Software, 74*(11), 1–26. https://doi.org/10.18637/jss.v074.i11

Nuijten, M. B., Hartgerink, C. H. J., van Assen, M. A. L. M., Epskamp, S., & Wicherts, J. M. (2016). The prevalence of statistical reporting errors in psychology (1985–2013). *Behavior Research Methods, 48*(4), 1205–1226. https://doi.org/10.3758/s13428-015-0664-2

Patki, N., Wedge, R., & Veeramachaneni, K. (2016). The Synthetic Data Vault. *2016 IEEE International Conference on Data Science and Advanced Analytics (DSAA)*, 399–410. https://doi.org/10.1109/DSAA.2016.49

Pellert, M., Lechner, C. M., Wagner, C., Rammstedt, B., & Strohmaier, M. (2024). AI psychometrics: Assessing the psychological profiles of large language models through psychometric inventories. *Perspectives on Psychological Science, 19*(5), 808–826. https://doi.org/10.1177/17456916231214460

Rao, D., Wong, E., & Callison-Burch, C. (2026). *Detecting and correcting reference hallucinations in commercial LLMs and deep research agents* [Preprint]. arXiv. https://arxiv.org/abs/2604.03173

Ravideshik, V. L., & Kejriwal, M. (2026). *Can AI evaluate AI scientists? A benchmarking study of autonomous research generation systems using automated multi-model review* [Preprint]. arXiv. https://arxiv.org/abs/2607.28631

Russell-Lasalandra, L. L., Christensen, A. P., & Golino, H. (2026). Generative psychometrics via AI-GENIE: Automatic item generation with network-integrated evaluation. *Behavior Research Methods*. https://doi.org/10.3758/s13428-026-03082-1

Sarkar, A., & Drosos, I. (2025). *Vibe coding: Programming through conversation with artificial intelligence* [Preprint]. arXiv. https://arxiv.org/abs/2506.23253

Schoenegger, P., Greenberg, S., Grishin, A., Lewis, J., & Caviola, L. (2025). AI can outperform humans in predicting correlations between personality items. *Communications Psychology*. https://doi.org/10.1038/s44271-025-00205-w

Siepe, B. S., Bartoš, F., Morris, T. P., Boulesteix, A.-L., Heck, D. W., & Pawel, S. (2024). Simulation studies for methodological research in psychology: A standardized template for planning, preregistration, and reporting. *Psychological Methods*. Advance online publication. https://doi.org/10.1037/met0000695

Silberzahn, R., Uhlmann, E. L., Martin, D. P., Anselmi, P., Aust, F., Awtrey, E., Bahník, Š., Bai, F., Bannard, C., Bonnier, E., Carlsson, R., Cheung, F., Christensen, G., Clay, R., Craig, M. A., Dalla Rosa, A., Dam, L., Evans, M. H., Flores Cervantes, I., . . . Nosek, B. A. (2018). Many analysts, one data set: Making transparent how variations in analytic choices affect results. *Advances in Methods and Practices in Psychological Science, 1*(3), 337–356. https://doi.org/10.1177/2515245917747646

Stadler, T., Oprisanu, B., & Troncoso, C. (2022). Synthetic data – anonymisation groundhog day. *Proceedings of the 31st USENIX Security Symposium*, 1451–1468. https://www.usenix.org/conference/usenixsecurity22/presentation/stadler

van de Schoot, R., de Bruin, J., Schram, R., Zahedi, P., de Boer, J., Weijdema, F., Kramer, B., Huijts, M., Hoogerwerf, M., Ferdinands, G., Harkema, A., Willemsen, J., Ma, Y., Fang, Q., Hindriks, S., Tummers, L., & Oberski, D. L. (2021). An open source machine learning framework for efficient and transparent systematic reviews. *Nature Machine Intelligence, 3*(2), 125–133. https://doi.org/10.1038/s42256-020-00287-7

Venkit, P. N., Laban, P., Zhou, Y., Huang, K.-H., Mao, Y., & Wu, C.-S. (2026). DeepTRACE: Auditing deep research AI systems for tracking reliability across citations and evidence. *International Conference on Learning Representations*. https://arxiv.org/abs/2509.04499

Walters, W. H., & Wilder, E. I. (2023). Fabrication and errors in the bibliographic citations generated by ChatGPT. *Scientific Reports, 13*, Article 14045. https://doi.org/10.1038/s41598-023-41032-5

Wulff, D. U., & Mata, R. (2025). Semantic embeddings reveal and address taxonomic incommensurability in psychological measurement. *Nature Human Behaviour, 9*, 944–954. https://doi.org/10.1038/s41562-024-02089-y

Xu, S., Yousuf, R. B., Lee, C. T., Muralidhar, N., Sharma, M., & Ramakrishnan, N. (2024). *Why LLMs are bad at synthetic table generation (and what to do about it)* [Preprint]. arXiv. https://arxiv.org/abs/2406.14541

Yamada, Y., Lange, R. T., Lu, C., Hu, S., Lu, C., Foerster, J., Clune, J., & Ha, D. (2025). *The AI Scientist-v2: Workshop-level automated scientific discovery via agentic tree search* [Preprint]. arXiv. https://arxiv.org/abs/2504.08066

# Appendix 1. Worked example: a metadata-only prompt and the kind of R code an LLM should return

*Dataset description (metadata only).* Two-arm trial (mindfulness against control; $n = 90$ per arm), adults aged 18 to 65 with right-skewed age (median about 32), 62% women. GAD-7 at baseline and post-test: integers from 0 to 21, right-skewed, baseline median about 6 (interquartile range 3 to 10), latent baseline–post correlation about .6, and about 8% of post-test scores missing, with missingness rising with baseline severity. Stroop task: 50 congruent and 50 incongruent trials per person; ex-Gaussian reaction times ($\mu$ about 520 ms, $\sigma$ about 55, $\tau$ about 120) with about 60 ms interference on $\mu$; $\tau$ rises with anxiety and incongruence; 1% contaminant trials between 150 and 3000 ms; participant random-intercept standard deviation about 45 ms.

*Prompt.* "I cannot share raw data. Using only the description below, write self-contained R code that (1) simulates a dataset with explicit, commented generating parameters; (2) prints a check table comparing simulated summaries with my targets; (3) fits a beta-binomial GAMLSS for post-test GAD-7 adjusting for baseline, with group affecting dispersion; (4) fits an ex-Gaussian GAMLSS for reaction time with a random participant intercept and $\tau$ depending on congruency and anxiety; (5) fits a robust linear mixed model to log reaction time and a Yuen trimmed-means test on change scores; (6) reports whether the generating parameters are recovered. Use set.seed(). Do not invent properties I did not specify; list every assumption."

```r
## =====================================================================
##  GAD-7 / Stroop study: simulation + analysis pipeline
##  Written from a verbal description only; no raw data were used.
## ---------------------------------------------------------------------
##  0  Setup
##  1  Generating parameters  (every number tagged [target] / [assumed])
##  2  Simulation functions
##  3  Simulate the dataset (single seed)
##  4  Check table: simulated summaries vs targets
##  5  Beta-binomial GAMLSS for post-test GAD-7
##  6  Ex-Gaussian GAMLSS for reaction time
##  7  Robust LMM on log RT, Yuen test on change scores
##  8  Parameter-recovery report (single seed)
##  9  Replication check for the fast models (bias, SE, CI coverage)
## 10  Assumptions list (printed)
##
##  Tags in Section 1:
##    [target]   a number taken from, or calibrated to hit, a stated target
##    [assumed]  a number the description did not specify; chosen by the
```

```r
##               analyst and listed in Section 10 — re-tag as needed
## =====================================================================

## ---- 0  Setup --------------------------------------------------------
suppressPackageStartupMessages({
  library(MASS); library(dplyr); library(tidyr)
  library(gamlss); library(robustlmm); library(WRS2)
})
options(width = 150)
MAIN_SEED <- 20261110
N_REP     <- 200   # replications for the fast models (Section 9); 0 to skip
N_REP_RT  <- 0     # replications for the ex-Gaussian model (~1 min each); 0 to skip

## ---- 1  Generating parameters ---------------------------------------
P <- list(
  ## design
  n             = 180,   # [assumed] participants; 1:1 control : mindfulness
  n_trials      = 50,    # [assumed] Stroop trials per congruency condition per person
  ## demographics (independent of everything else)
  p_female      = 0.62,  # [assumed] P(female)
  age_shape     = 2.2,   # [assumed] age = 18 + Gamma(shape, scale), capped at age_max
  age_scale     = 7.3,   # [assumed]
  age_max       = 65,    # [assumed]
  ## GAD-7 (0-21), beta-binomial on a latent bivariate-normal propensity
  gad_p0        = 0.30,  # [target] baseline mean proportion of max score -> median ~ 6
  gad_sd        = 0.70,  # [target] latent SD on logit scale; calibrated so IQR ~ 3-10
  gad_r         = 0.60,  # [assumed] pre-post latent correlation
  gad_phi       = 6,     # [assumed] beta-binomial precision; SAME in both groups
  b_group       = -0.35, # [assumed] TRUE group effect, logit(mean) at post-test
  ## missingness of post-test GAD-7 (MAR on baseline score)
  miss_b0       = -3.40, # [target] logit intercept; calibrated so missing ~ 8%
  miss_b1       = 0.12,  # [assumed] logit slope per baseline GAD-7 point
  ## reaction time: ex-Gaussian = N(mu, sigma) + Exp(tau)
  rt_mu0        = 520,   # [assumed] mu, congruent trials, ms
  rt_incong     = 60,    # [assumed] mu increment for incongruent trials, ms
  rt_sd_id      = 45,    # [assumed] SD of participant random intercept in mu, ms
  rt_sigma      = 55,    # [assumed] Gaussian SD; constant
  rt_tau0       = 120,   # [assumed] tau at baseline GAD-7 = 0, congruent, ms
  rt_tau_gad    = 0.03,  # [assumed] log-tau slope per baseline GAD-7 point
  rt_tau_incong = 0.25,  # [assumed] log-tau increment for incongruent trials
  ## contaminants
  lapse_p       = 0.01,  # [assumed] proportion of trials replaced by lapses
  lapse_lo      = 150,   # [assumed] lapse RT ~ Uniform(lapse_lo, lapse_hi) ms
  lapse_hi      = 3000   # [assumed]
)

## Targets for the check table (NA = no target was specified)
TARGETS <- data.frame(
  quantity  = c("GAD-7 baseline median", "GAD-7 baseline Q1", "GAD-7 baseline Q3",
                "GAD-7 baseline prop. zeros", "post-test missing (prop.)",
                "RT median (ms)", "RT 99th percentile (ms)"),
  target    = c(6, 3, 10, NA, 0.08, NA, NA),
  tolerance = c(1, 1, 1, NA, 0.02, NA, NA)
)

## ---- 2  Simulation functions ----------------------------------------
rbetabinom <- function(eta, phi, size = 21) {
  p <- plogis(eta)
  rbinom(length(p), size, rbeta(length(p), p * phi, (1 - p) * phi))
}

simulate_persons <- function(P, n = P$n) {
  id    <- factor(seq_len(n))
  group <- factor(rep(c("control", "mindfulness"), length.out = n))
  sex   <- factor(sample(c("female", "male"), n, TRUE,
                         prob = c(P$p_female, 1 - P$p_female)))
  age   <- round(pmin(18 + rgamma(n, P$age_shape, scale = P$age_scale), P$age_max))
  z     <- mvrnorm(n, c(0, 0), matrix(c(1, P$gad_r, P$gad_r, 1), 2))
  eta0  <- qlogis(P$gad_p0) + P$gad_sd * z[, 1]
  eta1  <- qlogis(P$gad_p0) + P$gad_sd * z[, 2] + P$b_group * (group == "mindfulness")
  gad0  <- rbetabinom(eta0, P$gad_phi)
  gad1  <- rbetabinom(eta1, P$gad_phi)
  miss  <- rbinom(n, 1, plogis(P$miss_b0 + P$miss_b1 * gad0)) == 1
  gad1_obs <- gad1; gad1_obs[miss] <- NA
  data.frame(id, group, sex, age, gad0, gad1 = gad1_obs, gad1_full = gad1,
             miss, u = rnorm(n, 0, P$rt_sd_id))
}

simulate_trials <- function(P, person) {
  tr <- expand_grid(id = person$id, trial = seq_len(P$n_trials),
```

```
                    cond = factor(c("congruent", "incongruent"),
                                  levels = c("congruent", "incongruent"))) |>
    left_join(person[, c("id", "gad0", "u")], by = "id") |>
    mutate(incong = as.numeric(cond == "incongruent"),
           mu  = P$rt_mu0 + u + P$rt_incong * incong,
           tau = P$rt_tau0 * exp(P$rt_tau_gad * gad0 + P$rt_tau_incong * incong),
           rt  = rnorm(n(), mu, P$rt_sigma) + rexp(n(), 1 / tau))
  lapse <- rbinom(nrow(tr), 1, P$lapse_p) == 1
  tr$rt[lapse] <- runif(sum(lapse), P$lapse_lo, P$lapse_hi)
  as.data.frame(tr[, c("id", "trial", "cond", "gad0", "rt")])
}

simulate_study <- function(P, seed) {
  set.seed(seed)
  person <- simulate_persons(P)
  list(person = person, trials = simulate_trials(P, person))
}

## gamlss's vcov() re-reads the data by name from the global environment.
## For fits made inside a function or loop the data must be visible there,
## otherwise summary() silently falls back to QR-based standard errors.
fit_bb <- function(dd) {
  assign(".bb_data", dd, envir = .GlobalEnv)
  gamlss(cbind(gad1, 21 - gad1) ~ gad0 + group + age + sex,
         sigma.formula = ~ group, family = BB, data = .bb_data, trace = FALSE)
}
fit_rt <- function(tr) {
  assign(".rt_data", tr, envir = .GlobalEnv)
  gamlss(rt ~ cond * gad0 + random(id), nu.formula = ~ cond + gad0,
         family = exGAUS, data = .rt_data,
         control = gamlss.control(n.cyc = 200, trace = FALSE))
}
complete_cases <- function(person) {
  dd <- na.omit(person[, c("gad1", "gad0", "group", "age", "sex")])
  dd$change <- dd$gad1 - dd$gad0
  dd
}

## ---- 3  Simulate (single seed) --------------------------------------
sim    <- simulate_study(P, MAIN_SEED)
person <- sim$person
trials <- sim$trials
d1     <- complete_cases(person)

## ---- 4  Check table --------------------------------------------------
## Two columns are compared with the targets: the population value implied
## by the generating parameters (large simulation; this is what calibration
## controls) and the value realised in this n = 180 sample (which carries
## sampling noise: e.g. SE of a proportion near 0.08 is about 0.02).
set.seed(MAIN_SEED + 1e6)
big     <- simulate_persons(P, n = 40000)         # reused in Section 8
big_tr  <- simulate_trials(P, simulate_persons(P, n = 2000))
summ_chk <- function(pp, tr) {
  q <- quantile(pp$gad0, c(.25, .75))
  c(median(pp$gad0), q[1], q[2], round(mean(pp$gad0 == 0), 3),
    round(mean(pp$miss), 3), round(median(tr$rt)), round(quantile(tr$rt, .99)))
}
check <- TARGETS
check$population <- summ_chk(big, big_tr)
check$this_sample <- summ_chk(person, trials)
status <- function(x) ifelse(is.na(check$target), "no target specified",
                             ifelse(abs(x - check$target) <= check$tolerance,
                                    "ok", "MISS"))
check$pop_status    <- status(check$population)
check$sample_status <- status(check$this_sample)
cat("\n==== 4. Check table: targets vs generating process vs this sample (seed",
    MAIN_SEED, ") ====\n")
print(check, row.names = FALSE)

## ---- 5  Beta-binomial GAMLSS: post-test GAD-7 ------------------------
## Mean: baseline + group (+ age, sex [assumed]); dispersion: group.
m_bb <- gamlss(cbind(gad1, 21 - gad1) ~ gad0 + group + age + sex,
               sigma.formula = ~ group, family = BB, data = d1, trace = FALSE)
cat("\n==== 5. Beta-binomial GAMLSS ====\n"); summary(m_bb)

## ---- 6  Ex-Gaussian GAMLSS: reaction time ----------------------------
## gamlss() rejects any NA in `data` (even unused columns), so pass only
## the model variables; this keeps every RT trial, including trials from
## participants whose post-test GAD-7 is missing.
m_rt <- gamlss(rt ~ cond * gad0 + random(id),
```

```r
               nu.formula = ~ cond + gad0,        # tau, log link
               family = exGAUS, data = trials,
               control = gamlss.control(n.cyc = 200, trace = FALSE))
cat("\n==== 6. Ex-Gaussian GAMLSS ====\n"); summary(m_rt)

## ---- 7  Robust sensitivity analyses ----------------------------------
m_rob <- rlmer(log(rt) ~ cond * gad0 + (1 | id), data = trials)
cat("\n==== 7a. Robust LMM on log RT (sensitivity; no generating value on log scale) ====\n")
print(summary(m_rob))
cat("\n==== 7b. Yuen 20% trimmed-means test on change scores ====\n")
yu <- yuen(change ~ group, data = d1, tr = 0.2); print(yu)

## ---- 8  Parameter-recovery report (single seed) ----------------------
## Helper: stacked coefficient table (mu, sigma, nu, ...) with labelled rows
coef_table <- function(m) {
  invisible(capture.output(s <- summary(m, save = TRUE)))
  ct <- as.data.frame(s$coef.table)[, 1:2]; names(ct) <- c("est", "se")
  pars <- m$parameters
  ## coef() lists smoother terms such as random(id); summary() does not
  terms <- lapply(pars, function(p) {
    nm <- names(coef(m, what = p)); nm[!grepl("^[[:alnum:]._]+\\(", nm)] })
  stopifnot(sum(lengths(terms)) == nrow(ct))
  ct$param <- rep(pars, lengths(terms))
  ct$term  <- unlist(terms)
  ct
}
pick <- function(ct, param, term) ct[ct$param == param & ct$term == term, c("est", "se")]

## Large-sample estimands of the BB model under this DGP.
## The model conditions on observed baseline GAD-7, not on the latent
## propensity, so (i) the group coefficient can be attenuated relative to
## b_group and (ii) the dispersion absorbs residual latent variance and is
## NOT comparable to 1/phi. These estimands are the fair benchmark.
big_d  <- complete_cases(big)
m_big  <- fit_bb(big_d)
ct_big <- coef_table(m_big)
## Population 20% trimmed-mean difference in change scores (complete cases).
## WRS2::yuen reports first level minus second, i.e. control - mindfulness.
yuen_truth <- mean(big_d$change[big_d$group == "control"],     trim = .2) -
  mean(big_d$change[big_d$group == "mindfulness"], trim = .2)

ct_bb <- coef_table(m_bb); ct_rt <- coef_table(m_rt)
rec <- rbind(
  data.frame(model = "BB",  quantity = "mu: group (logit)",
             generating = P$b_group,
             estimand   = pick(ct_big, "mu", "groupmindfulness")$est,
             pick(ct_bb, "mu", "groupmindfulness"),
             note = "compare with estimand: conditioning on observed gad0 attenuates"),
  data.frame(model = "BB",  quantity = "sigma: group (log)",
             generating = 0,
             estimand   = pick(ct_big, "sigma", "groupmindfulness")$est,
             pick(ct_bb, "sigma", "groupmindfulness"),
             note = "true null: phi equal in both groups"),
  data.frame(model = "BB",  quantity = "sigma: intercept (log)",
             generating = log(1 / P$gad_phi),
             estimand   = pick(ct_big, "sigma", "(Intercept)")$est,
             pick(ct_bb, "sigma", "(Intercept)"),
             note = "NOT comparable to 1/phi; compare with estimand"),
  data.frame(model = "exG", quantity = "mu: intercept (ms)",
             generating = P$rt_mu0, estimand = NA,
             pick(ct_rt, "mu", "(Intercept)"), note = ""),
  data.frame(model = "exG", quantity = "mu: incongruent (ms)",
             generating = P$rt_incong, estimand = NA,
             pick(ct_rt, "mu", "condincongruent"), note = ""),
  data.frame(model = "exG", quantity = "mu: gad0",
             generating = 0, estimand = NA,
             pick(ct_rt, "mu", "gad0"), note = "true null"),
  data.frame(model = "exG", quantity = "mu: incongruent x gad0",
             generating = 0, estimand = NA,
             pick(ct_rt, "mu", "condincongruent:gad0"), note = "true null"),
  data.frame(model = "exG", quantity = "sigma: intercept (log)",
             generating = log(P$rt_sigma), estimand = NA,
             pick(ct_rt, "sigma", "(Intercept)"),
             note = "inflated by lapses, by design"),
  data.frame(model = "exG", quantity = "nu/tau: intercept (log)",
             generating = log(P$rt_tau0), estimand = NA,
             pick(ct_rt, "nu", "(Intercept)"),
             note = "inflated by lapses, by design"),
  data.frame(model = "exG", quantity = "nu/tau: incongruent (log)",
             generating = P$rt_tau_incong, estimand = NA,
```

```
             pick(ct_rt, "nu", "condincongruent"), note = ""),
  data.frame(model = "exG", quantity = "nu/tau: gad0 (log)",
             generating = P$rt_tau_gad, estimand = NA,
             pick(ct_rt, "nu", "gad0"), note = ""),
  data.frame(model = "Yuen", quantity = "20% trimmed mean diff. (C - M)",
             generating = NA, estimand = yuen_truth,
             est = yu$diff, se = (yu$conf.int[2] - yu$conf.int[1]) / (2 * qt(.975, yu$df)),
             note = "estimand from 40k-person simulation")
)
rec$ref   <- ifelse(is.na(rec$estimand), rec$generating, rec$estimand)
rec$lo    <- rec$est - qnorm(.975) * rec$se
rec$hi    <- rec$est + qnorm(.975) * rec$se
rec$covered <- rec$lo <= rec$ref & rec$ref <= rec$hi
num <- c("generating", "estimand", "est", "se", "lo", "hi")
rec[num] <- lapply(rec[num], round, 3)
cat("\n==== 8. Parameter recovery, single seed ====\n")
cat("ref = estimand where defined, else generating value; CI = Wald 95%.\n",
    "exG standard errors are approximate (gamlss NOTE on random() terms).\n\n")
print(rec[, c("model", "quantity", "generating", "estimand", "est", "se",
              "lo", "hi", "covered", "note")], row.names = FALSE)

## ---- 9  Replication check (fast models) ------------------------------
if (N_REP > 0) {
  cat("\n==== 9. Replication over", N_REP, "seeds: BB model and Yuen test ====\n")
  ref_mu  <- pick(ct_big, "mu", "groupmindfulness")$est
  ref_sig <- pick(ct_big, "sigma", "groupmindfulness")$est
  out <- t(sapply(seq_len(N_REP), function(r) {
    s  <- simulate_study(P, MAIN_SEED + r)
    dd  <- complete_cases(s$person)
    fit <- tryCatch(fit_bb(dd), error = function(e) NULL)
    if (is.null(fit)) return(rep(NA, 6))
    ct <- coef_table(fit)
    a <- pick(ct, "mu", "groupmindfulness"); b <- pick(ct, "sigma", "groupmindfulness")
    y <- yuen(change ~ group, data = dd, tr = 0.2)
    c(a$est, a$se, b$est, b$se, y$diff, y$conf.int)
  }))
  colnames(out) <- c("mu_g", "mu_se", "sig_g", "sig_se", "yuen_d", "yuen_lo", "yuen_hi")
  out <- as.data.frame(out); ok <- complete.cases(out)
  summ <- function(est, se, ref, lo = est - 1.96 * se, hi = est + 1.96 * se)
    c(ref = ref, mean_est = mean(est), bias = mean(est) - ref,
      emp_sd = sd(est), mean_se = mean(se), coverage = mean(lo <= ref & ref <= hi))
  rep_tab <- rbind(
    "BB mu: group"   = summ(out$mu_g[ok],  out$mu_se[ok],  ref_mu),
    "BB sigma: group"= summ(out$sig_g[ok], out$sig_se[ok], ref_sig),
    "Yuen trimmed diff" = summ(out$yuen_d[ok], NA, yuen_truth,
                               lo = out$yuen_lo[ok], hi = out$yuen_hi[ok]))
  cat("converged:", sum(ok), "/", N_REP, "\n")
  print(round(rep_tab, 3))
}
if (N_REP_RT > 0) {
  cat("\n==== 9b. Replication over", N_REP_RT, "seeds: ex-Gaussian nu coefficients ====\n")
  out_rt <- t(sapply(seq_len(N_REP_RT), function(r) {
    s <- simulate_study(P, MAIN_SEED + 5000 + r)
    f <- fit_rt(s$trials)
    ct <- coef_table(f)
    c(unlist(pick(ct, "nu", "condincongruent")), unlist(pick(ct, "nu", "gad0")))
  }))
  colnames(out_rt) <- c("tau_inc", "tau_inc_se", "tau_gad", "tau_gad_se")
  out_rt <- as.data.frame(out_rt)
  print(round(rbind(
    "tau: incongruent" = summ(out_rt$tau_inc, out_rt$tau_inc_se, P$rt_tau_incong),
    "tau: gad0"        = summ(out_rt$tau_gad, out_rt$tau_gad_se, P$rt_tau_gad)), 3))
}

## ---- 10  Assumptions -------------------------------------------------
assumptions <- c(
  "Design: n = 180, 1:1 allocation, 50 Stroop trials per congruency condition (100 per person); no
trial-order, practice or fatigue effects.",
  "Sex ~ Bernoulli(0.62 female); age = 18 + Gamma(2.2, 7.3) capped at 65; both independent of
group, anxiety and RT. Age and sex enter the BB mean model as covariates.",
  "Anxiety propensity is bivariate normal (pre, post) with r = 0.6 on the logit scale; baseline
mean = logit(0.30), latent SD = 0.70 (calibrated to median 6, IQR 3-10).",
  "GAD-7 scores are beta-binomial with 21 trials and precision phi = 6, identical in both groups:
the 'group affects dispersion' term in the BB model is tested against a true null.",
  "The group effect is -0.35 on the logit of the post-test mean; no group difference at
baseline.",
  "Post-test GAD-7 is missing at random given baseline: logit P(missing) = -3.40 + 0.12 * GAD-
7_baseline (intercept calibrated to ~8%). Complete-case analysis; no imputation.",
  "The BB model is evaluated against its large-sample estimand (40k-person fit), not against phi,
because it conditions on the observed baseline score rather than the latent propensity; its
```

```
dispersion therefore absorbs residual latent variance.",
  "RT is ex-Gaussian: mu = 520 + u_i + 60 * incongruent (u_i ~ N(0, 45^2)); sigma = 55 constant;
tau = 120 * exp(0.03 * GAD-7_baseline + 0.25 * incongruent). 'Anxiety' in tau is the BASELINE
score. Anxiety has no effect on mu, so gad0 and the interaction in mu are true nulls.",
  "1% of trials are lapses, Uniform(150, 3000) ms, independent of everything. They inflate the
fitted sigma and tau intercepts; this is intended and the robust models are the sensitivity
check.",
  "gamlss standard errors for fixed effects in a model with random() are approximate (gamlss
prints this NOTE); coverage figures for the ex-Gaussian model inherit that.",
  "The robust LMM on log RT has no generating parameter to recover (the log of an ex-Gaussian sum
has no closed form); it is reported as a direction/sensitivity check only.",
  "Yuen's test uses 20% trimming on change = post - pre among complete cases; its benchmark is the
population trimmed-mean difference from the 40k-person simulation.",
  "A single seed shows the estimates land near their references; bias and coverage are assessed in
the replication block (BB and Yuen only by default; the ex-Gaussian replication is optional
because each fit takes about a minute)."
)
cat("\n==== 10. Assumptions (everything the description did not specify) ====\n")
cat(sprintf(" %2d. %s\n", seq_along(assumptions), assumptions), sep = "")
```

Three rules govern use of the sandbox. First, run the check table before anything else; if the simulated marginals miss the targets, correct the generator, not the model. Second, wrap simulation and fitting in a loop to estimate bias, coverage and power, which turns the sandbox into a small Monte Carlo study (Section 5.3). Third, freeze the script and run it once on the real data inside the secure environment. Sandbox results are never evidence about the phenomenon. They show that the code runs and that the model recovers a data-generating process the researcher specified. Real data will have features that were not described, such as multimodality, ceiling effects and attrition patterns, and these are the features LLM-generated data under-represent.